\documentclass[10pt,letterpaper,twocolumn]{article}
\usepackage[T1]{fontenc}
\usepackage[utf8]{inputenc}
\usepackage{mathptmx}

\usepackage{microtype}
\usepackage[top=1in,bottom=1in,left=.82in,right=.82in,columnsep=.28in]{geometry}
\usepackage{amsmath,amssymb,amsthm,booktabs,array,graphicx}
\usepackage[font=small,labelfont=bf]{caption}
\usepackage[round]{natbib}
\usepackage{xcolor}
\usepackage[colorlinks=true,allcolors=link,pdftitle={Share the Model, Share the Labels: Gradient-Boosted Trees Can Reveal Their Training Targets},pdfauthor={Tetsuji Kuboyama}]{hyperref}
\definecolor{link}{HTML}{1F3F66}
\DeclareMathOperator{\rank}{rank}
\DeclareMathOperator{\im}{im}
\newcommand{\R}{\mathbb{R}}
\theoremstyle{plain}
\newtheorem{proposition}{Proposition}
\newtheorem{theorem}{Theorem}
\makeatletter
\def\verbatim@font{\normalfont\footnotesize\ttfamily}
\renewcommand\section{\@startsection{section}{1}{\z@}{-2.6ex plus -.5ex minus -.2ex}{1.2ex plus .2ex}{\normalfont\large\bfseries\raggedright}}
\renewcommand\subsection{\@startsection{subsection}{2}{\z@}{-2ex plus -.4ex minus -.2ex}{.8ex plus .1ex}{\normalfont\normalsize\bfseries\raggedright}}
\makeatother
\title{\bfseries Share the Model, Share the Labels:\\Gradient-Boosted Trees Can Reveal Their Training Targets}
\author{Tetsuji Kuboyama\\[2pt]\normalsize Computer Centre, Gakushuin University, Tokyo, Japan\\\normalsize\href{mailto:ori-arxiv@tk.cc.gakushuin.ac.jp}{\nolinkurl{ori-arxiv@tk.cc.gakushuin.ac.jp}}}
\date{}
\begin{document}
\maketitle
\begin{abstract}
Sharing a gradient-boosted regression model can amount to sharing the target values (labels) on which it was trained. Each leaf value is computed from an average over a group of training rows, which seems to hide the individual values. However, different trees group the same rows differently, and with squared loss a recipient who knows the features of the training rows can recover individual targets by solving linear equations. From LightGBM models with default settings and 1,000 training rows, we recovered on average 95.0\% of the targets of seven public datasets almost exactly (within 0.0005 standard deviations), compared with 0.66\% for the models' own predictions. We also recovered all 1,460 house prices to the dollar from a model published by a third party, and all 100,000 arrival delays to the minute from a flight model selected by cross-validation. Models with few trees reveal less, but the test error does not indicate how much. When cross-validation chose the number of trees for 120 samples of 1,000 flights, recovery to the minute had a median of 10.3\% and ranged from 4.5\% to 100\%. A single additional tree can determine hundreds of targets while the test error remains almost unchanged. Sampling the rows for each tree did not prevent recovery from LightGBM models when the order of the training rows was known, because the draws can be repeated from the saved seed. We describe checks that a provider can perform before releasing a model.
\end{abstract}

\section{Introduction}
Suppose that a company shares a salary prediction model with a department that already knows the job titles and years of service of the employees in the training set. The salaries themselves are withheld, and each value stored in the leaves of the model is computed from an average over a group of employees. This paper shows that the department can nevertheless often compute individual salaries from the model.

We study gradient-boosted tree ensembles, which are widely used for tabular data. Their implementations save the splits and the leaf values of every tree, and each leaf value is computed from an average over the training rows that reach the leaf. A single average over many rows hides the individual values, because they can change without changing the average. However, different trees group the same rows differently, and a change that does not affect the averages of one tree can affect those of another. The averages of all trees together can therefore determine the individual values.

\begin{figure}[t]
\centering
\includegraphics{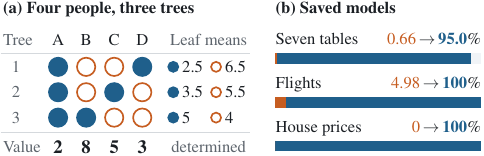}
\caption{(a) Leaf means from three trees determine the values of all four people. Filled and open circles mark the members of the two leaves. The first two trees alone are not sufficient, since A and B could be increased and C and D decreased by the same amount without changing any mean. (b) Percentage of training targets matched by ordinary prediction (orange) and by recovery (blue) in Section~\ref{sec:recovery}: seven tables within the tight tolerance, 100,000 flights to the minute, and 1,460 house prices to the dollar.}
\label{fig:four}
\end{figure}

Figure~\ref{fig:four} shows this effect with four people and three groupings. The group means are given directly for illustration, and Section~\ref{sec:sums} explains how the corresponding sums are obtained from saved leaf values. The leaf sums that contain A are 5, 7 and 10, and the two leaf sums of each tree add up to 18, the total over all four people. Since the three sums count A three times and everyone else once, A's value is $(5+7+10-18)/2=2$. The remaining values follow in the same way.

The same calculation applies to a trained model. The recipient passes the training rows through the trees, converts each leaf value into a sum of targets, and solves the resulting linear system. This requires neither training another model nor querying the provider. It does not exploit a software defect either, because it uses only the values that a boosted model stores in order to make predictions.

In an interview study, five of 25 AI developers described inference and inversion attacks on models as hard to carry out and uncommon \citep{klymenko2025future}. Our attack is elementary, and this makes the disclosure more serious. For a default LightGBM model, a recipient who has the training features needs only a few lines of code and a standard least-squares solver (Figure~\ref{fig:code} in Appendix~\ref{app:setup}). The same calculation allows a provider to check a model before sharing it. The condition under which sums determine an individual value has been known for decades \citep{chin1982auditing}, and the relation between leaf values and label counts has been noted for the first tree of boosted classifiers \citep{cheng2021secureboost,digennaro2025timberstrike}. To our knowledge, prior work has not combined the leaf sums of all trees of a saved gradient-boosted regression model, and has not measured how accurately a recipient who knows the training features can recover individual targets from them. Our main findings are as follows.
\begin{itemize}
\setlength{\itemsep}{1pt}\setlength{\parskip}{0pt}
\item Saved models can reveal most of their training targets. With default settings and 1,000 training rows, 95\% to 97\% of the targets were recovered almost exactly from LightGBM \citep{ke2017lightgbm}, scikit-learn \citep{pedregosa2011scikit} and CatBoost \citep{prokhorenkova2018catboost} models, and about 82\% from XGBoost \citep{chen2016xgboost} models. The same calculation recovered every target in its recorded unit from a model of 100,000 rows selected by cross-validation and from a model published by a third party. Training each tree on a random sample of the rows did not prevent recovery when the recipient knew the order of the rows (Section~\ref{sec:recovery}).
\item A single tree can determine most targets at once. In LightGBM models trained on 120 samples of 1,000 flights, one tree always raised the number of uniquely determined targets by at least 900, while the test error hardly changed. Many targets were recovered correctly even before this tree (Section~\ref{sec:trees}).
\item This can happen when many of the values that are still undetermined depend on the same unknown quantity, so that one additional independent equation determines them together. Whether it happens depends on how the trees group the rows and not on the size of the leaf values, which is why the test error does not indicate it (Section~\ref{sec:why}).
\item A minimum leaf size and the deletion of the leaf counts did not prevent recovery. Rounding the leaf values prevented almost exact recovery but not all of the disclosure. With enough trees, a list of 20,000 candidates containing the 1,000 training rows was sufficient in place of the training rows themselves (Section~\ref{sec:list}). We describe checks that a provider can perform before release (Section~\ref{sec:guard}).
\end{itemize}

\section{Targets as Solutions of a Linear System}
\label{sec:sums}
\subsection{Setting}
The training set consists of $n$ rows with features $x_i$ and confidential targets $y_i$. The recipient has the saved splits and leaf values and knows the features of the training rows in the form used by the model. This situation arises when one organization has the attributes and another has the outcome. In online advertising, for example, a publisher knows the features and an advertiser knows the conversions \citep{ghazi2023regression}. Section~\ref{sec:list} considers recipients who have only a list of candidate rows.

We study squared-loss boosting in which every leaf value is computed from all training rows that reach the leaf, with equal weights. The order of the rows then does not matter. Section~\ref{sec:sampling} extends the calculation to leaf values computed from a random sample of the rows. The splits may be chosen from a sample in either case, because the recipient reads them from the model and does not need to know how they were chosen. By default, all rows are used for both steps in LightGBM \citep{lightgbm2026parameters}, XGBoost \citep{xgboost2026parameters} and, for tables of up to 10,000 rows, the histogram-based boosting of scikit-learn \citep{sklearn2026histgradientboosting}. CatBoost by default samples rows when it trains on a CPU, but only to choose the splits (Appendix~\ref{app:setup}). The update rule and its parameters are known, and the initial prediction is known or can be inferred from the file (Appendix~\ref{app:setup}).

\subsection{From leaf values to sums}
Boosting adds trees sequentially \citep{friedman2001greedy}. Let $F_i$ be the prediction for row $i$ before a tree is added. For squared loss with learning rate $\eta>0$ and L2 penalty $\lambda\ge0$, a leaf containing the set of rows $\ell$ receives the value
\begin{equation}
 w_\ell=\eta\,\frac{\sum_{i\in\ell}(y_i-F_i)}{|\ell|+\lambda}.
 \label{eq:leaf}
\end{equation}
The recipient obtains $\ell$ by passing the rows through the tree and $F_i$ from the preceding trees. The only unknown in \eqref{eq:leaf} is the sum of the targets, which is
\begin{equation}
 \sum_{i\in\ell}y_i=\sum_{i\in\ell}F_i+\frac{w_\ell}{\eta}\,(|\ell|+\lambda).
 \label{eq:sum}
\end{equation}
For binary classification with log loss, the analogous calculation gives the number of positive examples in each leaf (Appendix~\ref{app:proofs}).

Let $A$ be the matrix with one row per leaf and one column per training example, where $A_{\ell i}=1$ if example $i$ falls in leaf $\ell$ and $A_{\ell i}=0$ otherwise. Collecting \eqref{eq:sum} over all leaves of all trees gives $Ay=s$, where $s$ is known. Among the solutions we take the one closest to the vector $p$ of the model's predictions,
\begin{equation}
 \hat y=p+A^{+}(s-Ap),
 \label{eq:solve}
\end{equation}
where $A^+$ is the pseudoinverse. If the initial prediction is constant, $p$ lies in the row space of $A$ and \eqref{eq:solve} reduces to $A^+s$. Figure~\ref{fig:code} in Appendix~\ref{app:setup} gives a complete implementation for LightGBM.

\subsection{Unique determination}
A target is \emph{determined} if it takes the same value in every real solution of $Ay=s$. The following theorem collects the basic facts. Part (b) is the classical criterion for auditing sum queries \citep{chin1982auditing}.

\begin{theorem}
\label{thm:basic}
Let the sums be exact and the rows and partitions correct.
\begin{enumerate}
\setlength{\itemsep}{1pt}\setlength{\parskip}{0pt}
\item[(a)] $\|\hat y-y\|_2\le\|p-y\|_2$.
\item[(b)] Target $i$ is determined if and only if the unit vector $e_i$ lies in the row space of $A$, and in this case $\hat y_i=y_i$.
\item[(c)] If tree $t$ has $L_t$ leaves, the number of determined targets is at most $\rank A\le\min\{n,\,1+\sum_t(L_t-1)\}$.
\end{enumerate}
\end{theorem}
\begin{proof}
Let $P=I-A^{+}A$ be the orthogonal projection onto $\ker A$. Then $\hat y-y=P(p-y)$, which proves (a). Two solutions differ by an element of $\ker A$, so target $i$ is determined exactly when $e_i$ is orthogonal to $\ker A$, which proves (b). Distinct unit vectors are linearly independent, so the number of determined targets is at most $\rank A$. The rows of $A$ belonging to one tree sum to the all-ones vector. Each tree therefore adds at most $L_t-1$ dimensions to this common direction, and (c) follows.
\end{proof}

By (a), the recovered values are at least as close to the targets as the predictions, measured by the sum of squared errors. By (c), a tree with 31 leaves contributes at most 30 independent equations beyond the total over all rows. A model with too few leaves cannot determine all targets, although it may still allow accurate estimates of many of them.

The same information can also be obtained from the predictions. For fixed partitions, boosted predictions are a linear function $p=Hy$ of the targets \citep{geertsema2026axil}, and this function has the same kernel as $A$.

\begin{theorem}\label{thm:equiv}
Suppose that boosting follows \eqref{eq:leaf} from the mean of the targets, with $0<\eta<2$ and $\lambda\ge0$. For fixed partitions,
\[
 \ker H=\ker A\qquad\text{and}\qquad H^+p=A^+s .
\]
\end{theorem}

The proof is given in Appendix~\ref{app:proofs}. Removing the leaf values from the file therefore does not protect the targets if the splits and exact predictions for all training rows are released.

In practice the stored numbers have finite precision. If they yield $s=Ay+\delta$, the error decomposes as $\hat y-y=P(p-y)+A^+\delta$ with orthogonal terms. The first term is zero for every determined target, and the second is the effect of the numerical errors.

\section{Experimental Setup}
\paragraph{Data.}
We use seven public tables from the Rdatasets collection \citep{arelbundock2026rdatasets} with 1,000 training rows each, listed in Appendix~\ref{app:setup}, and flights departing from New York in 2013 \citep{chow2020nycflights13}. For the flights we predict the arrival delay from eleven attributes, including the departure delay. The delay is recorded in whole minutes. The studies of the number of trees use disjoint training samples of 1,000 flights and a common test set of 20,000 flights, and the large-scale study uses two disjoint samples of 100,000 flights.

\paragraph{Evaluation.}
Recovery is measured on the training rows, since their targets are the confidential values. Prediction error is measured on rows not used for training. With $\sigma$ denoting the standard deviation of the training targets, we call an estimate \emph{tight} if its absolute error is below $0.0005\sigma$ and \emph{close} if it is below $0.1\sigma$. For the flights we also report the percentage of estimates that equal the recorded delay after rounding to the nearest minute. As a baseline, we score the ordinary predictions of the model on the same rows by the same criteria. This baseline, called \emph{fit} in the tables, represents what the recipient would learn by using the model as intended. The recovery procedure never uses the true targets.

\section{Recovery from Saved Models}
\label{sec:recovery}
\subsection{Default settings}
Table~\ref{tab:default} reports recovery from models with default parameters. By default CatBoost builds 1,000 trees and the other implementations build 100. For LightGBM, scikit-learn and CatBoost, 95\% to 97\% of the targets were recovered within the tight tolerance, compared with less than 1\% for the ordinary predictions. When we kept only the first 100 trees of the CatBoost models, tight recovery was 73.9\%.

The rates vary among the datasets (Table~\ref{tab:perdata} in the appendix). For LightGBM they range from 73.4\% on computer prices to 99.6\% on tobacco sales. The table of computer prices contains many products with identical features, and the sums cannot separate rows that fall in the same leaf in every tree. XGBoost recovered 81.5\% on average but only 4.1\% on municipal spending.

\begin{table}[t]
\caption{Training targets matched by models with default settings (\%). Means over seven datasets with three samples each.}
\label{tab:default}
\centering\small
\begin{tabular*}{\columnwidth}{@{\extracolsep{\fill}}lrrrr@{}}
\toprule
&\multicolumn{2}{c}{Tight}&\multicolumn{2}{c}{Close}\\
\cmidrule(lr){2-3}\cmidrule(lr){4-5}
&Fit&Recovered&Fit&Recovered\\
\midrule
LightGBM&0.66&95.00&54.92&97.72\\
XGBoost&1.80&81.51&81.56&92.17\\
scikit-learn&0.60&94.98&54.49&97.80\\
CatBoost&0.76&96.70&56.82&98.20\\
\bottomrule
\end{tabular*}
\end{table}

High rates could also result from targets that are easy to predict from the features. To rule out this explanation, we shuffled the targets within twelve samples of 1,000 flights before training. In every sample, we recovered at least 99.8\% of the shuffled delays to the minute as soon as the model had enough trees to determine at least 900 targets. The ordinary predictions matched 2.17\% on average.

\subsection{Larger datasets and model selection}
We trained models on a sample of 100,000 flights (A) and selected two settings by three-fold cross-validation, one with 31 and one with 127 leaves per tree. We then trained models with the same two settings on the second sample (B). Table~\ref{tab:flights} shows that the two settings have similar test errors, with a difference of seven or eight seconds. The recovery rates, however, differ greatly. From the models with 127 leaves we recovered all 100,000 delays to the minute in both samples, whereas ordinary predictions matched about 5\%.

The models with 31 leaves provide at most 66,061 independent equations by Theorem~\ref{thm:basic}(c), which is too few to determine all targets. Recovery still matched more than twice as many delays as ordinary prediction.

\begin{table}[t]
\caption{Models trained on 100,000 flights. Test RMSE is computed on 127,342 other flights. Recovered counts the training delays matched to the minute. The two settings also differ in the learning rate. Recovery from the models with 31 leaves may be underestimated, because the iterative solver was stopped after 3,000 iterations (Appendix~\ref{app:setup}).}
\label{tab:flights}
\small\centering
\begin{tabular*}{\columnwidth}{@{\extracolsep{\fill}}lrr@{}}
\toprule
&31 leaves&127 leaves\\
\midrule
Trees&2,202&1,584\\
Bound on determined targets&66,061&100,000\\
Test RMSE (minutes), A&14.83&14.71\\
Test RMSE (minutes), B&14.67&14.54\\
Recovered, A&10,026&100,000\\
Recovered, B&10,557&100,000\\
\bottomrule
\end{tabular*}
\end{table}

We applied the same selection procedure to four complete tables with 20,640 to 53,940 rows (Table~\ref{tab:whole}). For house values it selected 1,105 trees. Of the 20,640 targets, 83.1\% were recovered within the tight tolerance, compared with 0.24\% for ordinary prediction. Within the close tolerance, the rates were 100\% and 43.9\%. For income and food share, it selected 102 and 74 trees, and close recovery exceeded ordinary prediction by less than two percentage points. For diamonds, close recovery was 89.1\%, compared with an already high 82.3\% for ordinary prediction. The bound in the table concerns unique determination and can be much lower than the fraction of accurate estimates.

\begin{table*}[t]
\caption{Complete tables with the setting and the number of trees selected by three-fold cross-validation. The setting with 31 leaves and learning rate 0.05 was selected for all four tables. Bound is the bound of Theorem~\ref{thm:basic}(c) as a percentage of the rows. Bound and Fit refer to the models trained on all rows. For the last two columns we kept the settings and the number of trees, used 80\% of the rows for each tree and assumed that the order of the rows was known (Section~\ref{sec:sampling}). All rates are percentages of the training targets.}
\label{tab:whole}
\centering\small
\begin{tabular}{@{}lrrrrrrrrr@{}}
\toprule
&&&&\multicolumn{2}{c}{Fit}&\multicolumn{2}{c}{Recovered}&\multicolumn{2}{c}{Recovered, 80\% of rows}\\\cmidrule(lr){5-6}\cmidrule(lr){7-8}\cmidrule(l){9-10}
Target&Rows&Trees&Bound&Close&Tight&Close&Tight&Close&Tight\\\midrule
House value&20,640&1,105&100.0&43.9&0.2&100.0&83.1&100.0&100.0\\
Husband's income&22,272&102&13.7&12.0&0.0&13.8&0.3&13.9&0.1\\
Food share&23,972&74&9.3&11.8&0.1&12.4&0.2&12.8&0.1\\
Diamond price&53,940&386&21.5&82.3&1.0&89.1&2.9&89.7&5.5\\
\bottomrule
\end{tabular}
\end{table*}

\subsection{Models published by third parties}
\label{sec:public}
The same calculation works on models trained by others. One public repository contains a LightGBM model of house prices without its training data \citep{nickzub2023}. The features of the 1,460 training rows are available from a separate public source, and the records are a subset of the Ames housing data \citep{decock2011ames}. With these features we recovered all 1,460 prices to the nearest dollar. The ordinary predictions matched none of them to the dollar and had a median absolute error of \$4,113.

This model was found in a search of GitHub for LightGBM model files, which yielded 37 files with suitable settings. We could reconstruct the training features for 24 of them. In 17 of the 24, the target or a lagged copy of it is itself among the features, so recovering the target would reveal little. Table~\ref{tab:public} reports the remaining seven, and Appendix~\ref{app:public} accounts for all 37 files.

\begin{table*}[t]
\caption{Third-party models whose targets are not among the features. The number of determined targets is computed from the model and the features alone. For the first model, six predictions met the tight tolerance and none matched to the nearest dollar.}
\label{tab:public}
\centering\small
\begin{tabular}{@{}lrrrrrr@{}}
\toprule
Target&Rows&Trees&Leaves&Determined&Recovered (tight)&Fit (tight)\\\midrule
House price, all rows \citep{nickzub2023}&1,460&100&3,100&1,460&1,460&6\\
House price, second model&445&93&1,611&445&445&4\\
Wine quality score&1,151&67&2,077&897&1,151&1\\
Traffic volume&2,547&100&3,100&1,677&1,677&3\\
Compound activity (pIC$_{50}$)&213&150&450&5&5&0\\
Peptide class, 22 features&532&100&2,077&526&532&2\\
Peptide class, 531 features&532&100&2,094&532&532&14\\
\bottomrule
\end{tabular}
\end{table*}

In all 24 files, every determined target was recovered within the tight tolerance. Recovery was not always possible. The model of compound activity consists of trees with three leaves, and only 5 of its 213 targets were recovered. The wine scores and peptide classes are discrete, and the rounded predictions already reproduce most of them. The seven models show that recovery is feasible and not that confidential data were exposed.

\subsection{Trees trained on samples of the rows}
\label{sec:sampling}
A common option computes each tree from a random sample of the rows. The sums in \eqref{eq:sum} then include only the sampled rows, and the recipient has to know which rows these are. LightGBM draws them with a pseudorandom generator and writes its seed to the model file. A recipient who knows the order of the training rows can therefore repeat the draws and set up the equations for the sampled rows. The leaf counts in the file show whether the draws are consistent with the model (Appendix~\ref{app:sampling}).

The order meant here is the one in which the rows were passed to the learner, after any filtering and shuffling. A recipient may know it because they supplied the feature table and the provider kept its order. It can also be public. The repository of the house-price model in Section~\ref{sec:public} contains a second, tuned model, which uses an L1 penalty and a random sample of 80\% of the rows for each tree. A notebook in the repository allowed us to reproduce the split and the order of its 1,022 training rows, and we recovered all 1,022 prices to the dollar. This model shows that the order can be available. It adds little evidence of harm, because its ordinary predictions already had a median absolute error of \$1.59 and matched 166 prices to the dollar.

We trained LightGBM on the seven tables with 80\% and with 50\% of the rows for each tree, with three samples per table. In all 42 models every target was determined and recovered within the tight tolerance, compared with 95.0\% without sampling. Sampling increased recovery because it separates rows that always fall in the same leaves. Without sampling, 850 of the 1,112 undetermined targets in the 21 models belonged to such rows. The result was the same for a large model. When the 127-leaf model of sample A in Table~\ref{tab:flights} was trained with 80\% of the rows for each tree, we recovered all 100,000 delays within the tight tolerance. On the 127,342 test flights of that table, the RMSE of both models was 14.71 minutes.

Deleting the seed from the file did not help. Unless the user sets the sampling seed directly, LightGBM derives it from the general seed as one of at most 32,768 values. We tested all of them, and in each of the 42 models, which were trained with three different seeds, only the correct value reproduced the leaf counts. If the order of the rows is unknown, the draws cannot be repeated in this way. We then used the mean residual of the sampled rows in each leaf, which follows from the leaf value, as a noisy estimate of the mean residual of all training rows that reach the leaf. With 80\% of the rows per tree, close recovery was 60.5\%, compared with 53.4\% for the ordinary predictions, and tight recovery stayed below 1\%.

In our search of GitHub, 254 of the 477 files with squared loss had such sampling enabled, and all 254 contained its seed.

\section{Dependence on the Number of Trees}
\label{sec:trees}
A single additional tree can make most targets recoverable. For each of 120 samples of 1,000 flights, we located the first tree at which the sums determine at least 900 of the delays. On average, recovery to the minute was 36.79\% just before this tree and 98.59\% just after it, while the mean test RMSE changed by only 0.011 minutes.

\subsection{Recovery before and after determination}
Saving fewer trees yields fewer equations. To study this effect, we trained default LightGBM models on samples of 1,000 flights and evaluated each model after every added tree. Let $T$ be the smallest number of trees at which at least 900 of the 1,000 targets are determined. We computed $T$ separately for each sample from the partitions and verified the numbers of determined targets at $T-1$ and $T$ trees by integer arithmetic.

After 74 samples used for exploration, we evaluated 120 further samples. In all of them the number of determined targets rose by at least 900 when a single tree was added, and it was therefore at most 100 at $T-1$ trees. The threshold $T$ was between 39 and 43, with 57 of the samples at 41. Results for 60 samples from a new permutation of the flights were similar (Table~\ref{tab:variation} in the appendix).

Figure~\ref{fig:growth} shows recovery and test error as trees are added. Tight recovery stays low until about 38 trees and then rises quickly. Recovery to the minute begins earlier. At 38 trees, no sample had reached its threshold, yet recovery matched 16.65\% of the delays, compared with 4.07\% for ordinary predictions. At $T-1$ trees it matched 36.79\% on average and exceeded ordinary prediction in every sample (Table~\ref{tab:cv}). A target can therefore be recovered correctly in its original unit although the sums still permit other values.

\begin{figure}[t]\centering
\includegraphics{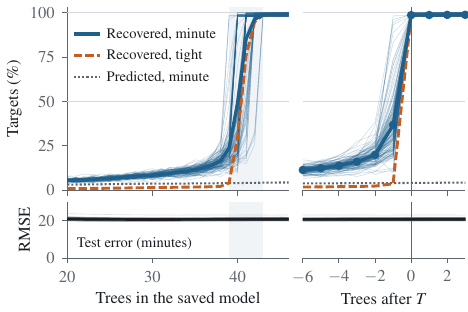}
\caption{Recovery from default LightGBM models (top) and their test error (bottom) after each tree. On the right, the samples are aligned at their thresholds $T$. Thin lines show the 120 samples of 1,000 flights, and thick lines show means. The shaded range contains all thresholds.}
\label{fig:growth}
\end{figure}

The tree at the threshold raised recovery to the minute to 98.59\% on average. In 100 of the 120 samples, this one tree raised recovery to the minute by at least 50 percentage points, while the test RMSE changed by a median of 0.062\% and by at most 0.376\%. When all samples are compared at the same step, from 40 to 41 trees, the mean recovery to the minute rose from 49.08\% to 85.20\%. Tight recovery increased by 95.31 percentage points on average when $T=41$ and by 1.14 points otherwise. The increase therefore depends on whether the sample reaches its threshold at this step, and not only on the size of the model. The test error changed similarly little in all samples (Appendix~\ref{app:variation}).

\subsection{Models selected by cross-validation}
In practice the number of trees is usually chosen by validation. We selected it from 1 to 1,000 by five-fold cross-validation and retrained on all 1,000 rows. The median choice was 33 trees, and the median recovery to the minute was 10.3\%. In 97 of the 120 samples the choice was below $T$. In these samples, recovery matched 11.36\% of the delays to the minute, compared with 3.78\% for ordinary predictions, and the mean absolute error on the training rows was 4.51 minutes, compared with 9.99. Recovery matched more delays than ordinary prediction in every one of these samples. In the most extreme of them, the 40 selected trees determined only 8 targets, but 932 of the 1,000 delays were recovered to the minute, compared with 34 matched by ordinary prediction. In the other 23 samples, recovery to the minute averaged 99.03\%, compared with 14.73\% for ordinary predictions, and tight recovery averaged 99.02\%. Large models were not required for this. In 19 of the 23 samples the selected model had between 42 and 98 trees, with average rates of 98.87\% and 5.02\%.

\begin{table}[t]
\caption{Recovery for 120 samples of 1,000 flights. CV denotes the number of trees selected by cross-validation. Test RMSE is in minutes, and the other columns are percentages of training targets. The last column refers to ordinary predictions.}
\label{tab:cv}
\small\centering
\setlength{\tabcolsep}{4pt}
\begin{tabular*}{\columnwidth}{@{\extracolsep{\fill}}lrrrrr@{}}
\toprule
&&&\multicolumn{2}{c}{To the minute}&\\\cmidrule(lr){4-5}
Trees&RMSE&Tight&Mean&Range&Fit\\\midrule
CV&20.909&20.42&28.16&4.5--100.0&5.88\\
$T-1$&20.846&3.72&36.79&10.0--98.2&4.08\\
$T$&20.857&98.57&98.59&97.5--100.0&4.20\\
\bottomrule
\end{tabular*}
\end{table}

The outcome was sensitive to the random assignment of the folds. When we repeated the selection with five fold assignments, the selected models fell on both sides of the threshold in 56 of the 120 samples. Within these samples, recovery to the minute averaged 12.79\% below $T$ and 98.77\% at or above it. Cross-validation estimates the prediction error, and its result is not evidence that the training targets are protected.

\subsection{Other implementations}
\label{sec:library}
The results of this section so far are for LightGBM. We also trained default models of all four implementations on the first 24 of the 120 samples (Table~\ref{tab:library}). Every model reached the threshold, and recovery to the minute was then at least 98.4\% on average, compared with less than 9\% for the ordinary predictions. The way in which the threshold was reached differed. With LightGBM and scikit-learn, at most 35 targets were determined at $T-1$ trees, and a single tree determined more than 940 at once. With XGBoost and CatBoost, 329 to 627 targets were already determined at $T-1$ trees, and the largest increase caused by one tree was between 373 and 671. A sudden increase is therefore common to all four implementations, but its size is not. In all 96 models, the tree at the threshold changed the test RMSE by less than 0.38\%.

XGBoost and CatBoost also create leaves that contain a single row. For such a leaf, \eqref{eq:sum} gives the individual target without solving a linear system. However, most targets were determined although their rows had never been in such a leaf. In the CatBoost models, 21,373 of the 24,000 training rows had never been alone in a leaf by tree $T$, yet all their targets were determined.

\begin{table}[t]
\caption{Default models on 24 samples of 1,000 flights. The columns show ranges over the samples for the threshold $T$, the number of targets determined at $T-1$ trees and the largest number determined by a single tree. The last two columns give mean recovery to the minute (\%).}
\label{tab:library}
\small\centering
\setlength{\tabcolsep}{2pt}
\begin{tabular*}{\columnwidth}{@{\extracolsep{\fill}}lrrrrr@{}}
\toprule
&&\multicolumn{2}{c}{Determined}&\multicolumn{2}{c}{To the minute}\\\cmidrule(lr){3-4}\cmidrule(lr){5-6}
&$T$&$T-1$&Increase&$T-1$&$T$\\\midrule
LightGBM&40--43&5--28&952--987&44.75&98.58\\
scikit-learn&39--43&10--35&948--988&41.35&98.42\\
XGBoost&29--38&341--627&373--655&76.22&99.94\\
CatBoost&78--95&329--612&388--671&69.97&100.00\\
\bottomrule
\end{tabular*}
\end{table}

\subsection{Other datasets}
On twelve further public tables with three samples each, 33 of the 36 default LightGBM models gave a tight recovery above 90\% (Table~\ref{tab:twelve} in the appendix). In 28 of the 36 models, at least 800 of 1,000 targets became determined when a single tree was added. When the number of trees was selected by cross-validation, only 10 of the 36 models exceeded 90\%, and the mean tight recovery was 28.80\%. Recovery also depended on the composition of the training set. It was higher for flights from adjacent dates than for flights sampled at random (Appendix~\ref{app:regroup}).

\section{Why One Tree Can Determine Many Targets}
\label{sec:why}
\subsection{Characterization}
The four people in Figure~\ref{fig:four} illustrate the reason. After two trees nobody is determined, because the values of A and B could be larger and those of C and D smaller by the same amount $t$. The four unknown values thus depend on a single unknown $t$. The third tree gives the value of $t$ and thereby determines all four people at once. The same can happen with hundreds of rows. If the values that are still undetermined all depend on one unknown quantity, a single additional independent equation determines all of them.

For the general case, note that before a tree is added, the targets can vary along the subspace $K=\ker A$ without changing any sum. Let $P$ be the orthogonal projection onto $K$, so that target $i$ is determined exactly when $Pe_i=0$.

\begin{proposition}
\label{prop:new}
Let $D$ be the leaf membership matrix of a new tree. A target $i$ with $Pe_i\ne0$ becomes determined when the equations of this tree are added if and only if
\[
 Pe_i\in\im(PD^\top).
\]
The rank of the system increases by $\dim\im(PD^\top)$.
\end{proposition}
\begin{proof}
After the tree is added, the remaining variation is $K'=\{v\in K: Dv=0\}$. For $v\in K$ we have $Dv=DPv$, so $K'$ is the orthogonal complement of $\im(PD^\top)$ within $K$. Target $i$ is determined if and only if $Pe_i$ is orthogonal to $K'$, which for a vector in $K$ means $Pe_i\in\im(PD^\top)$. The rank increases by $\dim K-\dim K'$.
\end{proof}

Here $Pe_i$ describes how target $i$ can still vary, and $\im(PD^\top)$ is spanned by the projections onto $K$ of the vectors that indicate the rows in each new leaf. If the new tree adds a single independent equation with coefficient vector $b$, the condition becomes $Pe_i=\alpha_iPb$ for some scalar $\alpha_i$. In that case $v_i=\alpha_i\,b^\top v$ for every $v\in K$, and all such targets vary in proportion to the same quantity $b^\top v$. The new equation gives the value of this quantity and thereby determines all of these targets. One equation can therefore determine many targets although it increases the rank by only one.

This case occurred in our experiments. In one of the 120 samples, tree 41 increased the rank from 992 to 993 and the number of determined targets from 16 to 981. Before this tree the solution set had only eight dimensions, but nearly every target could vary within it. In two other samples, a single independent equation determined 977 and 963 targets.

Not every sample behaves in this way. Among 144 samples in which we varied the composition of the training set, three reached the threshold in more than one step. In one of them, tree 39 determined 463 targets and tree 42 a further 495. Proposition~\ref{prop:new} describes the effect of a given tree. It does not predict at which tree greedy training will produce a large increase.

\subsection{Correct values that are not determined}
The minimum-norm solution can be correct before the target is determined. With exact sums and a constant initial prediction, the error of $\hat y_i$ is $-\langle Pe_i,y\rangle$. If the targets are integers, rounding gives the correct value whenever $|\langle Pe_i,y\rangle|<1/2$. This condition depends on the particular vector $y$, whereas determination requires $Pe_i=0$. In the 120 samples, 36.24\% of the targets that became determined at $T$ had already been matched to the minute at $T-1$. A recipient cannot tell from the model alone which of the undetermined estimates are correct.

\subsection{Relation to the test error}
The test error does not reveal this change for the following reason. Let $\Delta F$ be the vector of changes in the predictions on $m$ test rows caused by one tree. By the triangle inequality,
\[
 |\mathrm{RMSE}_t-\mathrm{RMSE}_{t-1}|\le\|\Delta F\|_2/\sqrt{m}.
\]
The right-hand side depends on the size of the leaf values, whereas the condition in Proposition~\ref{prop:new} depends only on how the trees group the training rows. In the following construction, the last tree determines every target although it changes the predictions by an arbitrarily small amount.

Let $n\ge4$ be a power of two, and let $u_1,\dots,u_{n-1}$ be mutually orthogonal vectors of length $n$ whose entries are $\pm1$ and sum to zero, such as the non-constant columns of a normalized Hadamard matrix. We use them as binary features and set $y=\sum_jc_ju_j$ with $c_1>\dots>c_{n-1}>0$. Consider greedy boosting with two leaves per tree, learning rate 1 and no regularization. Splitting on an unused $u_j$ removes the component $c_ju_j$ from the residual and reduces the squared error by $nc_j^2$. The trees therefore split on $u_1,u_2,\dots$ in this order. The indicator vectors of the two leaves of tree $j$ are $(\mathbf 1\pm u_j)/2$. Before the last tree, the kernel of $A$ is thus spanned by $u_{n-1}$, which has no zero entry, and no target is determined. The last tree reduces the kernel to zero and determines all $n$ targets. It changes each prediction only by $c_{n-1}$, which can be arbitrarily small. The estimates were already within $c_{n-1}$ of the targets before this tree, so the example concerns unique determination and not the accuracy of the estimates.

\section{Recipients Without the List of Training Rows}
\label{sec:list}
We return to models in which every leaf value is computed from all training rows that reach the leaf. We have assumed so far that the recipient knows which rows were used. A recipient with less information may know only a longer list that contains them, for example the list of all employees when the model was trained on those who answered a survey. The model file also stores the number of training rows in each leaf, and these counts provide information about membership.

Let $B$ be the leaf membership matrix of the candidates and $c$ the vector of stored counts. Let $z_i\in\{0,1\}$ indicate whether candidate $i$ was used. If the list contains all training rows, then
\begin{equation}
 Bz=c.
\end{equation}
We estimate $z$ by a continuous relaxation followed by tabu search \citep{glover1989tabu}. We then keep the equations whose counts agree with the selection and minimize the sum of absolute residuals, which reduces the influence of equations containing wrong rows \citep{candes2005decoding}. The minimization is approximated by iteratively reweighted least squares. The procedure uses neither the true membership nor the true targets. Details are given in Appendix~\ref{app:list}.

Table~\ref{tab:list} shows the results for lists of 20,000 flights that contain the 1,000 training rows. A joint success requires that a training row is selected and that its target is recovered within the tight tolerance. With 150 trees the procedure found 99.33\% of the training rows and succeeded jointly for 99.03\%. The result was similar when ten training rows were missing from the list. With 100 trees or fewer, the procedure could not identify the training rows reliably and the joint success rate was close to zero, although 99.82\% of the targets were recovered at 100 trees when the training rows were known. The 150 trees exceed the number selected by cross-validation (23 to 41) and increase the mean test RMSE by 3.84\%.

\begin{table}[t]
\caption{Recovery from a list of 20,000 candidates, nine samples of 1,000 training flights. Known gives tight recovery when the training rows are known, Found the percentage of training rows selected, and Joint the percentage selected and recovered. Test RMSE is in minutes.}
\label{tab:list}
\setlength{\tabcolsep}{3pt}
\small\centering
\begin{tabular*}{\columnwidth}{@{\extracolsep{\fill}}lrrrrrr@{}}
\toprule
&&&\multicolumn{2}{c}{Complete list}&\multicolumn{2}{c}{10 missing}\\\cmidrule(lr){4-5}\cmidrule(lr){6-7}
Trees&RMSE&Known&Found&Joint&Found&Joint\\\midrule
CV&21.920&12.28&12.21&0.01&11.90&0.00\\
100&22.476&99.82&38.97&0.08&39.08&0.08\\
150&22.762&99.87&99.33&99.03&98.18&97.74\\
\bottomrule
\end{tabular*}
\end{table}

The procedure also failed for a longer list. With 40,000 candidates and 150 trees, only 50.42\% of the selected rows were training rows, and the joint success rate fell to 0.07\%. These results apply to one procedure, and a stronger method could recover more.

\section{Safeguards and Release Checks}
\label{sec:guard}
\subsection{Common safeguards}
Table~\ref{tab:guard} shows what remains after several measures that a provider might consider. A minimum leaf size, a secret random seed, the deletion of the leaf counts and, when the order of the rows is known, row sampling did not prevent substantial disclosure in our experiments. Rounding the leaf values of LightGBM to multiples of $0.01\sigma$ reduced tight recovery from 95.0\% to 0.4\% and increased the cross-validated squared error only from 0.2247 to 0.2264 in units of the target variance. Some disclosure remained, with close recovery of 58.2\% compared with 51.8\% for the ordinary predictions and a mean squared error of 0.0216 compared with 0.0615 in the same units, and rounding gives no guarantee. Limiting the number of trees reduced tight recovery, but close recovery remained higher than for the ordinary predictions. Details are given in Appendix~\ref{app:guard}.

\begin{table*}[t]
\caption{Recovery that remains under common safeguards. Unless stated otherwise, the recipient knows the training rows and the values are means over the seven datasets with 1,000 training rows.}
\label{tab:guard}
\small\centering
\begin{tabular}{@{}p{.42\textwidth}p{.52\textwidth}@{}}
\toprule
Safeguard&Remaining recovery\\
\midrule
Default minimum leaf size setting of 20 (LightGBM)&95.0\% tight, compared with 0.66\% for ordinary predictions\\\addlinespace[2pt]
80\% of the rows per tree (LightGBM)&100\% tight if the order of the rows is known. Otherwise 60.5\% close, compared with 53.4\% for ordinary predictions, and 0.8\% tight\\\addlinespace[2pt]
Secret random seed (random forest \citep{breiman2001random}, 1,000 trees, minimum leaf size 5)&85.3\% close, compared with 38.8\% for ordinary predictions, and 1.3\% tight\\\addlinespace[2pt]
Leaf values rounded to multiples of $0.01\sigma$ (LightGBM)&58.2\% close, compared with 51.8\% for ordinary predictions, and 0.4\% tight\\\addlinespace[2pt]
Leaf counts deleted (all rows used for each tree)&No effect if the training rows are known. With 1,000 training rows among 1,800 candidates and 1,000 trees, all training rows were identified on two datasets.\\\addlinespace[2pt]
Few trees (housing data, 100 trees, 10,000 rows)&40.2\% close, compared with 32.8\% for ordinary predictions, and 0.48\% tight\\
\bottomrule
\end{tabular}
\end{table*}

Differential privacy provides a guarantee that does not depend on the recipient's method. As a simple illustration, we clipped the targets to a public range and added Laplace noise before training, which satisfies label differential privacy \citep{chaudhuri2011sample,ghazi2023regression}. At $\varepsilon=5$, recovery of the original delays to the minute fell to 0.98\%, but the test RMSE increased from 21.55 to 38.50 minutes. Other mechanisms may give a better trade-off between privacy and accuracy. This mechanism also does not hide which rows were used for training. Differential privacy for whole records bounds the advantage of membership inference \citep{yeom2018privacy} and has been implemented for boosted trees \citep{li2020dpboost}.

\subsection{Checks before release}
A provider holds the training data and can measure the disclosure directly. The provider should first decide which rows and features the recipient may know and how accurate a recovered value must be to count as a disclosure. We then suggest the following steps.
\begin{enumerate}
\setlength{\itemsep}{1pt}\setlength{\parskip}{0pt}
\item If every tree uses all rows, compute the bound of Theorem~\ref{thm:basic}(c). If it is smaller than $n$, the sums cannot determine all targets, but they may still determine or approximate many of them. With row sampling this bound does not hold, and the larger bound of Appendix~\ref{app:sampling} applies. For large models, full rank can be tested without the targets (Appendix~\ref{app:test}). With sampling, this test and the next step use the equations of Appendix~\ref{app:sampling}.
\item Apply \eqref{eq:solve} to the file that is to be released and compare the result with the training targets and with the ordinary predictions. The rank alone is not sufficient, because only six of the 33 models with tight recovery above 90\% in Table~\ref{tab:twelve} had full column rank. In the other 27 models, more than 90\% of the targets were recovered although not all of them were determined.
\item Compare candidate models with similar validation error. On the 120 flight samples, choosing the smallest number of trees whose validation RMSE was within 0.5\% of the minimum reduced recovery to the minute from 28.16\% to 12.38\%, with a mean test RMSE of 20.887 instead of 20.909 minutes.
\end{enumerate}
The third step does not always help. In 39 of 600 selections with five fold assignments, every model within the 0.5\% margin had reached the threshold $T$. If recovery is too accurate for every candidate, none of them should be released in this form. A low recovery rate does not prove that a model is safe, since the check evaluates only one method of recovery.

\section{Related Work}
\paragraph{Reconstruction and membership inference.}
Some training examples can be reconstructed from the parameters of neural network classifiers \citep{haim2022reconstructing}, and \citet{balle2022reconstructing} study an adversary who knows all training examples except one. Membership inference determines whether a given record was used for training \citep{shokri2017membership}. In our setting the stored leaf counts constrain the membership, and the targets follow from a linear system once the training rows are known.

\paragraph{Attacks on tree ensembles.}
\citet{ferry2024trained} reconstruct the training data of random forests for classification by constraint programming, using the class counts stored in the nodes. In federated boosting, the leaf values of the first tree have been shown to reveal the proportion of positive labels in each leaf \citep{cheng2021secureboost}, and \citet{digennaro2025timberstrike} build on this step to reconstruct the data of other clients. Labels can also be inferred by participants in vertical federated learning \citep{fu2022label,takahashi2023eliminating}. \citet{wu2020pivot} point out that a classification tree released in plaintext can allow parties who jointly know the features along a path to infer likely training labels. We consider regression, where the leaf values of all trees can be combined to recover individual continuous targets. We assume that the features are known, whereas \citet{ferry2024trained} reconstruct them. This assumption reduces the problem to a linear system, which can be solved for 100,000 rows.

\paragraph{Sum queries and linear reconstruction.}
The disclosure of individual values through overlapping sums has been studied for statistical databases \citep{chin1982auditing}. \citet{dinur2003revealing} showed that most entries of a binary database can be reconstructed from subset sums if the added noise is too small, a result that motivated later work on differential privacy. \citet{kasiviswanathan2013power} extended linear reconstruction to released statistics such as regression coefficients, for an attacker who knows the other attributes. We also assume that the other attributes are known. In our setting, the learning algorithm determines the groups over which the sums are taken, and the values of the sums are obtained from the saved model.

\paragraph{Linear representations of boosting.}
\citet{buhlmann2003boosting} analyze boosting with squared loss and linear base learners, for which the predictions are linear in the targets. \citet{geertsema2026axil} derive this representation for tree ensembles with fixed partitions and use it to attribute predictions to training examples. We use the same linearity to determine which targets can be recovered.

\paragraph{Release tools and policies.}
SACRO-ML \citep{smith2025sacro} supports the review of models before they leave a secure environment. Version 2.1.0 of the software \citep{sacroml2026} flagged all fourteen LightGBM and XGBoost regressors that we tested, on the basis of small groups of rows and the difference between the distributions of training and test losses. It does not evaluate the recovery of targets from sums. OpenSAFELY, a platform for the analysis of health records, permits gradient boosting machines only with exceptional prior permission and notes that for some types of models there is no recognized way to evaluate the disclosure risk \citep{opensafely2026policy}.

\section{Limitations}
The analysis assumes squared loss, known update rules and equal weights for all rows from which a leaf value is computed. Services that return predictions without the trees are outside its scope. When each tree is trained on a random sample of the rows, our method for repeating the draws uses the order of the training rows and a known generator. We tested it only for LightGBM. Without the order we have only a simple estimate, and we do not know how much a stronger method could recover. The recipient also needs feature values that reproduce the paths of the training rows through the trees.

The studies of the number of trees rely mainly on flights from one year, and samples from the same table are not independent populations. The threshold was defined after exploratory experiments, and the study was not preregistered. Our notion of determination considers all real solutions for fixed partitions. We did not use the information that the delays are integers or that the partitions were themselves chosen on the basis of the targets. The reported rates are therefore not upper bounds. The third-party models come from a keyword search and do not indicate how often confidential data are exposed.

\section{Conclusion}
Sharing a gradient-boosted regression model can amount to sharing its training targets. Each leaf value covers a group of rows, but the leaf values of all trees together give a linear system for the individual targets, which a recipient who knows the features can solve. With default settings, the solution recovered most targets, and it recovered all 1,460 prices from a model published by a third party. Training each tree on a random sample of the rows does not prevent this if the order of the rows is known and the sampling can be repeated. A low test error or model selection by cross-validation cannot show that the targets are protected, because a single additional tree can determine nearly all of them while the test error hardly changes. A low recovery rate for one method is no guarantee of protection. The release of a gradient-boosted regression model should be treated as a potential release of its training targets.

\section*{Ethical considerations}
We used public datasets for our experiments and evaluated publicly available third-party models. Some of the tables describe individuals or small areas. We did not attempt to identify anyone, and we report only aggregate recovery rates. We excluded one published model that describes the electricity use of a single household. The purpose of the study is to help providers detect unintended disclosure before they release a model.

\section*{Use of generative AI}
Claude (Anthropic) assisted the author in deriving and checking the proofs, designing experiments, writing and debugging code, analyzing results, reviewing the literature, and drafting the manuscript. The analysis code runs without a generative model. The author takes full responsibility for the content.

\section*{Acknowledgments}
This work was supported by JSPS KAKENHI Grant Number JP23K28151.

\setlength{\bibsep}{4pt plus 1pt}
\bibliographystyle{plainnat}
\bibliography{refs}

\begin{thebibliography}{41}
\providecommand{\natexlab}[1]{#1}
\providecommand{\url}[1]{\texttt{#1}}
\expandafter\ifx\csname urlstyle\endcsname\relax
  \providecommand{\doi}[1]{doi: #1}\else
  \providecommand{\doi}{doi: \begingroup \urlstyle{rm}\Url}\fi

\bibitem[Arel-Bundock(2026)]{arelbundock2026rdatasets}
Vincent Arel-Bundock.
\newblock {Rdatasets}: A collection of datasets originally distributed in
  various {R} packages, 2026.
\newblock Version 1.0.0.
  \href{https://vincentarelbundock.github.io/Rdatasets/}{Online}.

\bibitem[Balle et~al.(2022)Balle, Cherubin, and Hayes]{balle2022reconstructing}
Borja Balle, Giovanni Cherubin, and Jamie Hayes.
\newblock Reconstructing training data with informed adversaries.
\newblock In \emph{IEEE Symposium on Security and Privacy}, pages 1138--1156,
  2022.
\newblock \doi{10.1109/SP46214.2022.9833677}.

\bibitem[Breiman(2001)]{breiman2001random}
Leo Breiman.
\newblock Random forests.
\newblock \emph{Machine Learning}, 45\penalty0 (1):\penalty0 5--32, 2001.
\newblock \doi{10.1023/A:1010933404324}.

\bibitem[B{\"u}hlmann and Yu(2003)]{buhlmann2003boosting}
Peter B{\"u}hlmann and Bin Yu.
\newblock Boosting with the {$L_2$} loss: Regression and classification.
\newblock \emph{Journal of the American Statistical Association}, 98\penalty0
  (462):\penalty0 324--339, 2003.
\newblock \doi{10.1198/016214503000125}.

\bibitem[Cand{\`e}s and Tao(2005)]{candes2005decoding}
Emmanuel~J. Cand{\`e}s and Terence Tao.
\newblock Decoding by linear programming.
\newblock \emph{IEEE Transactions on Information Theory}, 51\penalty0
  (12):\penalty0 4203--4215, 2005.
\newblock \doi{10.1109/TIT.2005.858979}.

\bibitem[Chaudhuri and Hsu(2011)]{chaudhuri2011sample}
Kamalika Chaudhuri and Daniel Hsu.
\newblock Sample complexity bounds for differentially private learning.
\newblock In \emph{Proceedings of the 24th Annual Conference on Learning
  Theory}, volume~19 of \emph{Proceedings of Machine Learning Research}, pages
  155--186, 2011.

\bibitem[Chen and Guestrin(2016)]{chen2016xgboost}
Tianqi Chen and Carlos Guestrin.
\newblock {XGBoost}: A scalable tree boosting system.
\newblock In \emph{Proceedings of the 22nd ACM SIGKDD International Conference
  on Knowledge Discovery and Data Mining}, pages 785--794, 2016.
\newblock \doi{10.1145/2939672.2939785}.

\bibitem[Cheng et~al.(2021)Cheng, Fan, Jin, Liu, Chen, Papadopoulos, and
  Yang]{cheng2021secureboost}
Kewei Cheng, Tao Fan, Yilun Jin, Yang Liu, Tianjian Chen, Dimitrios
  Papadopoulos, and Qiang Yang.
\newblock {SecureBoost}: A lossless federated learning framework.
\newblock \emph{IEEE Intelligent Systems}, 36\penalty0 (6):\penalty0 87--98,
  2021.
\newblock \doi{10.1109/MIS.2021.3082561}.

\bibitem[Chin and {\"O}zsoyo{\u{g}}lu(1982)]{chin1982auditing}
Francis~Y. Chin and G{\"u}ltekin {\"O}zsoyo{\u{g}}lu.
\newblock Auditing and inference control in statistical databases.
\newblock \emph{IEEE Transactions on Software Engineering}, SE-8\penalty0
  (6):\penalty0 574--582, 1982.
\newblock \doi{10.1109/TSE.1982.236161}.

\bibitem[Chow(2020)]{chow2020nycflights13}
Michael Chow.
\newblock {nycflights13}: A data package for {NYC} flights, version 0.0.3.
\newblock \href{https://pypi.org/project/nycflights13/0.0.3/}{PyPI}, 2020.
\newblock Python port of the {R} package of the same name. Original data from
  the {US} Bureau of Transportation Statistics.

\bibitem[De~Cock(2011)]{decock2011ames}
Dean De~Cock.
\newblock {Ames, Iowa}: Alternative to the {Boston} housing data as an end of
  semester regression project.
\newblock \emph{Journal of Statistics Education}, 19\penalty0 (3), 2011.
\newblock \doi{10.1080/10691898.2011.11889627}.

\bibitem[Di~Gennaro et~al.(2025)Di~Gennaro, De~Lucia, Longari, Zanero, and
  Carminati]{digennaro2025timberstrike}
Marco Di~Gennaro, Giovanni De~Lucia, Stefano Longari, Stefano Zanero, and
  Michele Carminati.
\newblock {TimberStrike}: Dataset reconstruction attack revealing privacy
  leakage in federated tree-based systems.
\newblock \emph{Proceedings on Privacy Enhancing Technologies}, 2025\penalty0
  (4):\penalty0 566--584, 2025.
\newblock \href{https://doi.org/10.56553/popets-2025-0145}{Online}.

\bibitem[Dinur and Nissim(2003)]{dinur2003revealing}
Irit Dinur and Kobbi Nissim.
\newblock Revealing information while preserving privacy.
\newblock In \emph{Proceedings of the Twenty-Second ACM Symposium on Principles
  of Database Systems}, pages 202--210, 2003.
\newblock \doi{10.1145/773153.773173}.

\bibitem[Dwork and Roth(2014)]{dwork2014algorithmic}
Cynthia Dwork and Aaron Roth.
\newblock The algorithmic foundations of differential privacy.
\newblock \emph{Foundations and Trends in Theoretical Computer Science},
  9\penalty0 (3--4):\penalty0 211--407, 2014.
\newblock
  \href{https://www.cis.upenn.edu/~aaroth/Papers/privacybook.pdf}{Online}.

\bibitem[Ferry et~al.(2024)Ferry, Fukasawa, Pascal, and
  Vidal]{ferry2024trained}
Julien Ferry, Ricardo Fukasawa, Timoth{\'e}e Pascal, and Thibaut Vidal.
\newblock Trained random forests completely reveal your dataset.
\newblock In \emph{Proceedings of the 41st International Conference on Machine
  Learning}, volume 235 of \emph{Proceedings of Machine Learning Research},
  pages 13545--13569, 2024.
\newblock \href{https://proceedings.mlr.press/v235/ferry24a.html}{Online}.

\bibitem[Friedman(2001)]{friedman2001greedy}
Jerome~H. Friedman.
\newblock Greedy function approximation: A gradient boosting machine.
\newblock \emph{The Annals of Statistics}, 29\penalty0 (5):\penalty0
  1189--1232, 2001.
\newblock \doi{10.1214/aos/1013203451}.

\bibitem[Fu et~al.(2022)Fu, Zhang, Ji, Chen, Wu, Guo, Zhou, Liu, and
  Wang]{fu2022label}
Chong Fu, Xuhong Zhang, Shouling Ji, Jinyin Chen, Jingzheng Wu, Shanqing Guo,
  Jun Zhou, Alex~X. Liu, and Ting Wang.
\newblock Label inference attacks against vertical federated learning.
\newblock In \emph{31st USENIX Security Symposium}, pages 1397--1414, 2022.

\bibitem[Geertsema and Lu(2026)]{geertsema2026axil}
Paul Geertsema and Helen Lu.
\newblock {AXIL}: Exact instance attribution for gradient boosting.
\newblock \href{https://arxiv.org/abs/2301.01864}{arXiv:2301.01864v2}, 2026.

\bibitem[G{\'e}ron(2019)]{geron2019housing}
Aur{\'e}lien G{\'e}ron.
\newblock California housing data.
\newblock
  \href{https://github.com/ageron/handson-ml2/tree/master/datasets/housing}{Hands-On
  Machine Learning, 2nd ed., data repository}, 2019.

\bibitem[Ghazi et~al.(2023)Ghazi, Kamath, Kumar, Leeman, Manurangsi,
  Varadarajan, and Zhang]{ghazi2023regression}
Badih Ghazi, Pritish Kamath, Ravi Kumar, Ethan Leeman, Pasin Manurangsi,
  Avinash~V. Varadarajan, and Chiyuan Zhang.
\newblock Regression with label differential privacy.
\newblock In \emph{International Conference on Learning Representations}, 2023.
\newblock \href{https://arxiv.org/abs/2212.06074}{Online}.

\bibitem[Glover(1989)]{glover1989tabu}
Fred Glover.
\newblock Tabu search---part {I}.
\newblock \emph{ORSA Journal on Computing}, 1\penalty0 (3):\penalty0 190--206,
  1989.
\newblock \doi{10.1287/ijoc.1.3.190}.

\bibitem[Haim et~al.(2022)Haim, Vardi, Yehudai, Shamir, and
  Irani]{haim2022reconstructing}
Niv Haim, Gal Vardi, Gilad Yehudai, Ohad Shamir, and Michal Irani.
\newblock Reconstructing training data from trained neural networks.
\newblock In \emph{Advances in Neural Information Processing Systems},
  volume~35, 2022.

\bibitem[Kasiviswanathan et~al.(2013)Kasiviswanathan, Rudelson, and
  Smith]{kasiviswanathan2013power}
Shiva~Prasad Kasiviswanathan, Mark Rudelson, and Adam Smith.
\newblock The power of linear reconstruction attacks.
\newblock In \emph{Proceedings of the Twenty-Fourth Annual ACM-SIAM Symposium
  on Discrete Algorithms}, pages 1415--1433, 2013.
\newblock \doi{10.1137/1.9781611973105.102}.

\bibitem[Ke et~al.(2017)Ke, Meng, Finley, Wang, Chen, Ma, Ye, and
  Liu]{ke2017lightgbm}
Guolin Ke, Qi~Meng, Thomas Finley, Taifeng Wang, Wei Chen, Weidong Ma, Qiwei
  Ye, and Tie-Yan Liu.
\newblock {LightGBM}: A highly efficient gradient boosting decision tree.
\newblock In \emph{Advances in Neural Information Processing Systems},
  volume~30, pages 3146--3154, 2017.

\bibitem[Klymenko et~al.(2025)Klymenko, Meisenbacher, Kelley, Peddinti, Thomas,
  and Matthes]{klymenko2025future}
Alexandra Klymenko, Stephen Meisenbacher, Patrick~Gage Kelley, Sai~Teja
  Peddinti, Kurt Thomas, and Florian Matthes.
\newblock ``{We} are not future-ready'': Understanding {AI} privacy risks and
  existing mitigation strategies from the perspective of {AI} developers in
  {Europe}.
\newblock In \emph{Twenty-First Symposium on Usable Privacy and Security},
  pages 113--132, 2025.

\bibitem[Li et~al.(2020)Li, Wu, Wen, and He]{li2020dpboost}
Qinbin Li, Zhaomin Wu, Zeyi Wen, and Bingsheng He.
\newblock Privacy-preserving gradient boosting decision trees.
\newblock In \emph{Proceedings of the AAAI Conference on Artificial
  Intelligence}, volume~34, pages 784--791, 2020.

\bibitem[{LightGBM developers}(2026)]{lightgbm2026parameters}
{LightGBM developers}.
\newblock {LightGBM} parameters.
\newblock Version 4.7.0 documentation, 2026.
\newblock
  \href{https://lightgbm.readthedocs.io/en/v4.7.0/Parameters.html}{Online}.

\bibitem[{NickZub}(2023)]{nickzub2023}
{NickZub}.
\newblock Interpretable gradient boosting: {StandardModel.txt}.
\newblock
  \href{https://github.com/NickZub/Interpretable-Gradient-Boosting/blob/e42906e89f9019b249d093daa9eb14f2c6d83d4a/StandardModel.txt}{GitHub,
  commit e42906e}, 2023.

\bibitem[{OpenSAFELY}(2026)]{opensafely2026policy}
{OpenSAFELY}.
\newblock Analytic methods policy.
\newblock Last updated July 24, 2026.
\newblock
  \href{https://www.opensafely.org/policies-for-researchers/analytic-methods-policy/}{Online}.

\bibitem[Pace and Barry(1997)]{pace1997sparse}
R.~Kelley Pace and Ronald Barry.
\newblock Sparse spatial autoregressions.
\newblock \emph{Statistics \& Probability Letters}, 33\penalty0 (3):\penalty0
  291--297, 1997.
\newblock \doi{10.1016/S0167-7152(96)00140-X}.

\bibitem[Paige and Saunders(1982)]{paige1982lsqr}
Christopher~C. Paige and Michael~A. Saunders.
\newblock {LSQR}: An algorithm for sparse linear equations and sparse least
  squares.
\newblock \emph{ACM Transactions on Mathematical Software}, 8\penalty0
  (1):\penalty0 43--71, 1982.
\newblock \doi{10.1145/355984.355989}.

\bibitem[Pedregosa et~al.(2011)Pedregosa, Varoquaux, Gramfort, Michel, Thirion,
  Grisel, Blondel, Prettenhofer, Weiss, Dubourg, Vanderplas, Passos,
  Cournapeau, Brucher, Perrot, and Duchesnay]{pedregosa2011scikit}
F.~Pedregosa, G.~Varoquaux, A.~Gramfort, V.~Michel, B.~Thirion, O.~Grisel,
  M.~Blondel, P.~Prettenhofer, R.~Weiss, V.~Dubourg, J.~Vanderplas, A.~Passos,
  D.~Cournapeau, M.~Brucher, M.~Perrot, and E.~Duchesnay.
\newblock Scikit-learn: Machine learning in {P}ython.
\newblock \emph{Journal of Machine Learning Research}, 12:\penalty0 2825--2830,
  2011.

\bibitem[Prokhorenkova et~al.(2018)Prokhorenkova, Gusev, Vorobev, Dorogush, and
  Gulin]{prokhorenkova2018catboost}
Liudmila Prokhorenkova, Gleb Gusev, Aleksandr Vorobev, Anna~Veronika Dorogush,
  and Andrey Gulin.
\newblock {CatBoost}: Unbiased boosting with categorical features.
\newblock In \emph{Advances in Neural Information Processing Systems},
  volume~31, pages 6638--6648, 2018.

\bibitem[{SACRO-ML developers}(2026)]{sacroml2026}
{SACRO-ML developers}.
\newblock {SACRO-ML}, version 2.1.0.
\newblock \href{https://pypi.org/project/sacroml/2.1.0/}{PyPI}, 2026.
\newblock doi:10.5281/zenodo.7080279 (all versions).

\bibitem[{scikit-learn developers}(2026)]{sklearn2026histgradientboosting}
{scikit-learn developers}.
\newblock {HistGradientBoostingRegressor}.
\newblock scikit-learn 1.9 documentation, 2026.
\newblock
  \href{https://scikit-learn.org/1.9/modules/generated/sklearn.ensemble.HistGradientBoostingRegressor.html}{Online}.

\bibitem[Shokri et~al.(2017)Shokri, Stronati, Song, and
  Shmatikov]{shokri2017membership}
Reza Shokri, Marco Stronati, Congzheng Song, and Vitaly Shmatikov.
\newblock Membership inference attacks against machine learning models.
\newblock In \emph{IEEE Symposium on Security and Privacy}, pages 3--18, 2017.

\bibitem[Smith et~al.(2025)Smith, Preen, McCarthy, Albashir, Crespi-Boixader,
  Mumtaz, Cole, Liley, Migenda, Rogers, and Jones]{smith2025sacro}
Jim Smith, Richard~J. Preen, Andrew McCarthy, Maha Albashir, Alba
  Crespi-Boixader, Shahzad Mumtaz, Christian Cole, James Liley, Jost Migenda,
  Simon Rogers, and Yola Jones.
\newblock Safe machine learning model release from trusted research
  environments: The {SACRO-ML} package.
\newblock \href{https://arxiv.org/abs/2212.01233}{arXiv:2212.01233v4}, 2025.

\bibitem[Takahashi et~al.(2023)Takahashi, Liu, and
  Liu]{takahashi2023eliminating}
Hideaki Takahashi, Jingjing Liu, and Yang Liu.
\newblock Eliminating label leakage in tree-based vertical federated learning.
\newblock \href{https://arxiv.org/abs/2307.10318}{arXiv:2307.10318v2}, 2023.

\bibitem[Wu et~al.(2020)Wu, Cai, Xiao, Chen, and Ooi]{wu2020pivot}
Yuncheng Wu, Shaofeng Cai, Xiaokui Xiao, Gang Chen, and Beng~Chin Ooi.
\newblock Privacy preserving vertical federated learning for tree-based models.
\newblock \emph{Proceedings of the VLDB Endowment}, 13\penalty0 (11):\penalty0
  2090--2103, 2020.
\newblock \doi{10.14778/3407790.3407811}.

\bibitem[{XGBoost developers}(2026)]{xgboost2026parameters}
{XGBoost developers}.
\newblock {XGBoost} parameters.
\newblock Release 3.2 documentation, 2026.
\newblock
  \href{https://xgboost.readthedocs.io/en/release_3.2.0/parameter.html}{Online}.

\bibitem[Yeom et~al.(2018)Yeom, Giacomelli, Fredrikson, and
  Jha]{yeom2018privacy}
Samuel Yeom, Irene Giacomelli, Matt Fredrikson, and Somesh Jha.
\newblock Privacy risk in machine learning: Analyzing the connection to
  overfitting.
\newblock In \emph{IEEE Computer Security Foundations Symposium}, pages
  268--282, 2018.
\newblock \href{https://arxiv.org/abs/1709.01604}{Online}.

\end{thebibliography}
\clearpage
\appendix
\section{Data and Computation}
\label{app:setup}
\paragraph{Datasets.}
The seven tables are NOxEmissions (target LNOx), radarImage (Band.3), Computers (price), MunExp (expend), seals (delta\_lat), Cigar (sales) and quakes (depth). We removed row numbers, encoded yes/no attributes as 1 and 0, shuffled the rows and used the first 1,000. NOxEmissions and radarImage come from the R package robustbase, Computers, MunExp and Cigar from Ecdat, seals from ggplot2, and quakes from datasets. Each result is the mean over three shuffles of a table. Samples from the same table can share rows. The quakes table has exactly 1,000 rows, so its three samples contain the same rows in different orders. Table~\ref{tab:perdata} lists the results by dataset.

\begin{table}[h]
\caption{Tight recovery by dataset for models with default settings (\%). Means over three samples. The corresponding rates for ordinary predictions were at most 4.3\%.}
\label{tab:perdata}
\small\centering
\setlength{\tabcolsep}{1pt}
\begin{tabular*}{\columnwidth}{@{\extracolsep{\fill}}lrrrr@{}}
\toprule
Dataset&LightGBM&XGBoost&scikit-learn&CatBoost\\\midrule
Nitrogen oxides&99.4&99.9&99.5&100.0\\
Satellite image&99.5&100.0&99.5&100.0\\
Computer prices&73.4&77.5&73.8&77.1\\
Municipal spending&99.3&4.1&99.2&100.0\\
Seal movement&94.4&89.0&94.0&99.9\\
Tobacco sales&99.6&100.0&99.5&100.0\\
Earthquake depth&99.4&100.0&99.3&100.0\\
\bottomrule
\end{tabular*}
\end{table}

For the flights we removed records without an arrival delay. The attributes are month, day, actual and scheduled departure time, departure delay, scheduled arrival time, carrier, flight number, origin, destination and distance. Carriers and airports are encoded as integers in alphabetical order. For the large models, three-fold cross-validation on sample A compared 31 leaves with learning rates 0.1 and 0.05 and 127 leaves with learning rate 0.05. It selected 2,202, 3,000 and 1,584 trees, where 3,000 was the limit of the search. We retained the two settings with the lowest validation errors, which are the first and the third. They differ in the number of trees and the learning rate as well as in the number of leaves, so Table~\ref{tab:flights} does not isolate the effect of the number of leaves.

Table~\ref{tab:whole} uses the California housing data \citep{pace1997sparse,geron2019housing} (median\_house\_value), HI (husby, the income of the husband) and BudgetFood (wfood, the share of food in the expenditure) from Ecdat, and diamonds (price) from ggplot2. We used all rows and attributes and encoded text attributes as integers in alphabetical order. The selection compared the same three settings as for the flights, and the same folds were used for all of them. The rows were permuted with seed 41. The models with sampling use the settings and the number of trees selected without it, and cross-validation was not repeated for them.

\paragraph{Numerical solution.}
We used LightGBM 4.7.0, XGBoost 3.2.0, scikit-learn 1.9.1 and CatBoost 1.2.10. For tables with more than 10,000 rows, scikit-learn by default holds out 10\% of the rows for early stopping. This does not affect our experiments, in which it was used with 1,000 rows. CatBoost used an L2 penalty of 3 and chose the learning rate from the size of the training set and the number of trees. This rate, approximately 0.040943, is stored in the saved model, and we read it from there. Recovery depends on its exact value. With the rate rounded to 0.041, mean tight recovery fell from 96.70\% to 66.72\%. Although CatBoost used a sampling rate of 0.8 to choose the splits, its leaf values agreed with \eqref{eq:sum} for all training rows. The difference between the two sides, divided by the number of rows in the leaf, was below $10^{-6}\sigma$ in every nonempty leaf of the 21 models. LightGBM adds the initial prediction to the leaf values of the first tree. When all rows are used, the corrections of the first tree satisfy $\sum_\ell(|\ell|+\lambda)w_\ell=0$, and the initial prediction is therefore the average of the stored values with weights $|\ell|+\lambda$. We computed \eqref{eq:solve} by singular value decomposition or by LSQR \citep{paige1982lsqr} for up to 3,000 rows, and by LSQR for larger problems, dividing each equation by the square root of its leaf count. The result depends on the number of iterations. For the models of 100,000 flights we used 3,000 iterations, so the recovery from the models with 31 leaves may be underestimated. For Table~\ref{tab:whole} we allowed up to 20,000. With only 3,000, tight recovery for the house values was 25.9\% in one run and 26.1\% in another. With 60,000 allowed, the numbers of tight and close estimates for the house values were the same as with 20,000.

\paragraph{Samples.}
The samples are determined by the following seeds of the NumPy generator \texttt{default\_rng}. For each of the seven tables we took the first 1,000 rows of a permutation with seed $[5,s]$ for $s=41,42,43$. For the large models we permuted all flights with a recorded arrival delay with seed 41 and used the first 100,000 rows as sample A and the next 100,000 as sample B. For the samples of 1,000 flights we permuted the same flights with seed 24. Sample $i$ consists of the rows $1000i$ to $1000i+999$, counted from zero. The 120 samples are those with $1\le i\le125$ and $i$ not divisible by 21. The omitted samples are the training rows of the candidate lists in Section~\ref{sec:list}. Section~\ref{sec:library} uses the first 24 of them. The common test flights are the rows 300,000 to 319,999. The folds for cross-validation were shuffled with seed 0 in scikit-learn, with 0 to 4 when we repeated the selection.

\paragraph{Code.}
Figure~\ref{fig:code} gives a complete implementation of \eqref{eq:solve} for LightGBM. With the features of the 1,460 training rows, it recovered all prices of the first model in Table~\ref{tab:public} to the dollar. Applied to default models of the seven tables, it recovered 95.0\% of the targets within the tight tolerance, as in Table~\ref{tab:default}. For larger problems the dense solver has to be replaced by LSQR.

\begin{figure}[t]
\begin{verbatim}
import numpy as np, lightgbm as lgb

def recover(path, X, eta=0.1, lam=0.0):
  model = lgb.Booster(model_file=path)
  leaf = model.predict(X, pred_leaf=True)
  leaf = leaf.astype(int)
  A, s = [], []
  for t in range(leaf.shape[1]):
    k = leaf[:, t]
    n = np.bincount(k)
    w = np.array([model.get_leaf_output(t, j)
                  for j in range(len(n))])
    if t == 0:  # initial prediction
      f0 = np.average(w, weights=n + lam)
      F, w = np.full(len(X), f0), w - f0
    sums = np.bincount(k, F) + w/eta * (n + lam)
    rows = k == np.arange(len(n))[:, None]
    A.append(rows / np.sqrt(n)[:, None])
    s.append(sums / np.sqrt(n))
    F = F + w[k]
  A, s = np.vstack(A), np.concatenate(s)
  z = np.linalg.lstsq(A, s - A @ F, rcond=1e-9)[0]
  return F + z
\end{verbatim}
\caption{Recovery of the training targets from a LightGBM model file when all rows are used for each tree. The array \texttt{X} contains the features of the training rows, and \texttt{eta} and \texttt{lam} are the learning rate and the L2 penalty.}
\label{fig:code}
\end{figure}

We verified the main results with a second implementation that shares no functions with the first. It reproduced the thresholds, the selected numbers of trees and the numbers of delays matched to the minute for the 120 samples, and the recovery of all 100,000 delays by both models with 127 leaves.

\section{Proofs}
\label{app:proofs}
\paragraph{Binary classification.}
For log loss with a known initial prediction and a Newton step, a leaf receives the value
\[
 w_\ell=\eta\,\frac{\sum_{i\in\ell}(y_i-p_i)}{\sum_{i\in\ell}p_i(1-p_i)+\lambda},
\]
where $p_i$ is the probability predicted by the preceding trees. All quantities except $\sum_{i\in\ell}y_i$ can be computed, so the leaf value yields the number of positive examples. This relation has been used for the first tree by \citet{cheng2021secureboost} and \citet{digennaro2025timberstrike}.

\begin{proof}[Proof of Theorem~\ref{thm:equiv}]
Apply boosting with the given partitions to an arbitrary vector $v$ in place of $y$, starting from the mean of $v$, so that the final predictions are $Hv$. Consider a leaf with $m$ rows whose residuals sum to $r$. The tree subtracts $\eta r/(m+\lambda)$ from each of these residuals, which reduces their sum of squares by
\[
 \frac{\eta r^2}{m+\lambda}\Bigl(2-\frac{\eta m}{m+\lambda}\Bigr).
\]
Since $0<\eta<2$, this reduction is positive unless $r=0$. In the same way, subtracting the mean at the start reduces the sum of squares unless the mean is zero.

If $Hv=0$, the final residual equals $v$, and the sum of squares has not been reduced at any step. All residual sums are then zero, the residual remains equal to $v$ throughout, and hence $Av=0$. Conversely, if $Av=0$, the mean and all residual sums are zero, no step changes the residual, and $Hv=0$. This proves $\ker H=\ker A$. The vectors $H^+p=H^+Hy$ and $A^+s=A^+Ay$ are both the orthogonal projection of $y$ onto the orthogonal complement of this kernel, so they are equal.
\end{proof}

\section{Trees Trained on Samples of the Rows}
\label{app:sampling}
\paragraph{Repeating the draws.}
LightGBM divides the rows into blocks of 1,024 and runs one linear congruential generator per block, started from the sampling seed plus the index of the block. At each resampling step, a row is used if the next number of its block is below the sampling fraction, which is thus the probability that a row is used. Depending on the settings, the same sample serves one tree or several consecutive trees. The recipient repeats these steps and replaces $\ell$ in \eqref{eq:sum} by the sampled rows of the leaf. LightGBM starts from the mean $F_0$ of all training targets and adds it to the first tree. The mean of the sampled targets generally differs from $F_0$, so the corrections of the first tree need not sum to zero over the sampled rows, and $F_0$ cannot be read from this tree as in Appendix~\ref{app:setup}. We therefore treat $F_0$ as an additional unknown and add the equation $\sum_{i=1}^n y_i=nF_0$.

Theorem~\ref{thm:basic}(c) does not apply to these equations. Its bound uses the fact that the rows of $A$ belonging to one tree always sum to the all-ones vector. With sampling they sum to the indicator of the sampled rows, which changes from sample to sample. The equations of trees with $L_t$ leaves and the equation for $F_0$ have rank at most $1+\sum_tL_t$, so at most $\min\{n,1+\sum_tL_t\}$ targets are determined.

For the 42 models we used the samples of Appendix~\ref{app:setup} and set the general seed of LightGBM to 41, 42 or 43, the same number as for the sample. The 42 models therefore do not represent 42 different seeds.

\paragraph{Finding a deleted seed.}
For each of the 32,768 candidate seeds we repeat the draws for the first tree and compare the numbers of sampled rows per leaf with the stored counts. Seeds that agree are compared with the next tree. In all 42 models, only the seed that had been used remained.

\paragraph{Unknown order.}
If the order is unknown, the average of $y_i-F_i$ over the sampled rows of a leaf serves as an estimate of the average over all training rows in the leaf. This is an approximation, because the splits themselves depend on the sample. The initial prediction is approximated by the average of the first tree's leaf values weighted by the stored counts. We estimate the variance of the sampling error from the model and the prior variance of $y-p$ by marginal likelihood, as for rounded leaf values in Appendix~\ref{app:guard}. With 80\% of the rows per tree, the mean squared error was 0.030 for the recovered values and 0.068 for the ordinary predictions, in units of the target variance. With 50\% it was 0.079 and 0.110, but close recovery was not better than for the ordinary predictions (45.0\% and 45.7\%).

\paragraph{A published model.}
The repository of the first model in Table~\ref{tab:public} also contains a file \texttt{OptimizedModel.txt} with 6,240 trees. It uses 80\% of the rows for each tree and an L1 penalty $\alpha=90$. With such a penalty, a leaf value $w_\ell\ne0$ gives the sum in \eqref{eq:sum} plus $\alpha$ times the sign of $w_\ell$, and leaves with the value zero are omitted. A notebook in the repository shows how the 1,022 training rows were split off and in which order. Rounds in which no split was possible used up a draw without adding a tree. We therefore matched the trees in order to the draws that reproduce their leaf counts, and all 6,240 trees were matched within the 20,000 rounds recorded in the file. All 1,022 prices were determined and recovered to the dollar.

\section{A Rank Test Without Targets}
\label{app:test}
For large models the rank of $A$ is expensive to compute exactly. The following test needs only the splits and the features.
\begin{theorem}
Fix $A$, and let $G\in\R^{n\times k}$ have independent standard normal entries. For any matrix $Z$, let $R(Z)=\|G-A^\top Z\|_F^2$. If $\rank A<n$, then the probability that $R(Z)$ is below the lower $\alpha$ quantile of $\chi^2_k$ for some matrix $Z$ is at most $\alpha$.
\end{theorem}
\begin{proof}
Choose a unit vector $q\in\ker A$ independently of $G$. Then $R(Z)\ge\|q^\top(G-A^\top Z)\|^2=\|q^\top G\|^2$ for every $Z$, and $\|q^\top G\|^2$ has the distribution $\chi^2_k$.
\end{proof}
The bound holds for all $Z$ at once, so it does not matter how $Z$ is computed or when the computation stops. We minimize $R(Z)$ with an iterative solver and reject the hypothesis $\rank A<n$ when $R(Z)$ falls below the quantile. With $k=4$ and $\alpha=0.01$ the quantile is 0.297. For both flight models with 127 leaves $R(Z)$ fell below this value within 2,000 iterations, which took 10 and 12 minutes, so the hypothesis was rejected. If $R(Z)$ remains above the quantile, the test is inconclusive.

\section{Additional Results on the Number of Trees}
\subsection{Variation between samples}
\label{app:variation}
Table~\ref{tab:variation} compares the 120 samples of Section~\ref{sec:trees} with 60 samples from a new permutation of the same flights. The new samples are disjoint from each other and were drawn after the analysis of the first series, but 37\% of their flights also occur in it. In all 60, at least 900 targets became determined when a single tree was added, with $T$ between 39 and 43. In the first series, the step from 40 to 41 trees changed the test RMSE by similar amounts in all samples. The median absolute relative change was 0.053\%, 0.067\% and 0.050\% for samples with $T<41$, $T=41$ and $T>41$.

\begin{table}[h]
\caption{Recovery to the minute in two series of samples (\%).}
\label{tab:variation}
\small\centering
\begin{tabular*}{\columnwidth}{@{\extracolsep{\fill}}llrrr@{}}
\toprule
Series&Trees&Mean (SD)&Median&Fit\\\midrule
First 120&CV&28.16 (35.63)&10.30&5.88\\
&$T-1$&36.79 (18.58)&31.80&4.08\\
&$T$&98.59 (0.65)&98.40&4.20\\\midrule
New 60&CV&20.16 (28.94)&9.25&3.77\\
&$T-1$&43.96 (25.80)&32.15&3.93\\
&$T$&98.47 (0.69)&98.20&4.04\\
\bottomrule
\end{tabular*}
\end{table}

\subsection{Twelve further datasets}
Table~\ref{tab:twelve} gives the results for the datasets summarized in Section~\ref{sec:trees}. They are also taken from Rdatasets. Forbes2000 comes from the R package HSAUR, nlschools from MASS, and the others from Ecdat. The mean tight recovery over the 36 models was 96.20\% with 100 trees and 28.80\% with the number of trees selected by cross-validation.

\begin{table}[h]
\caption{Further datasets with 1,000 training rows. The middle columns give, for each of three samples, the number of targets determined by the tree at which at least 500 are first determined. The last two columns give mean tight recovery (\%).}
\label{tab:twelve}
\small\centering
\setlength{\tabcolsep}{3pt}
\begin{tabular*}{\columnwidth}{@{\extracolsep{\fill}}lrrrrr@{}}
\toprule
Dataset (target)&\multicolumn{3}{c}{Increase}&100 trees&CV\\\midrule
BudgetFood (wfood)&792&874&896&98.87&2.27\\
BudgetItaly (wfood)&858&818&834&98.67&99.93\\
Forbes2000 (marketvalue)&877&876&893&98.57&97.50\\
LaborSupply (lnhr)&847&871&884&95.30&0.27\\
Males (wage)&954&938&948&97.23&1.10\\
nlschools (lang)&727&730&725&79.80&0.73\\
PSID (earnings)&515&519&478&98.60&6.60\\
Star (tmathssk)&803&766&830&92.47&1.07\\
Tobacco (stobacco)&936&929&925&99.33&0.73\\
VietNamH (lntotal)&962&961&969&100.00&99.87\\
Wages (lwage)&886&873&856&95.53&33.80\\
Workinghours (hours)&967&974&956&100.00&1.77\\
\bottomrule
\end{tabular*}
\end{table}

\subsection{Composition of the training sample}
\label{app:regroup}
We took 36 groups of 1,000 consecutive flights and divided these 36,000 flights into 36 training samples in two ways. In the mixed grouping the rows were assigned at random, and in the local grouping each sample consisted of flights from two or three adjacent dates. The experiment was repeated with a disjoint pool of 36,000 flights. The number of trees was selected by five-fold cross-validation with five fold assignments. Recovery to the minute averaged 51.37\% for the mixed and 84.78\% for the local grouping in the first pool, and 67.70\% and 85.75\% in the second. The local samples reached the threshold more often, in 147 and 148 of 180 selections compared with 80 and 111. The pools cover only part of the year, so the mixed samples are not comparable to those of Section~\ref{sec:trees}. The grouping also changes the difficulty of the prediction problem.

\section{Procedure for Candidate Lists}
\label{app:list}
The inputs are the saved model, the features of $N$ candidates and the number $n$ of training rows.
\begin{enumerate}
\setlength{\itemsep}{1pt}\setlength{\parskip}{0pt}
\item Relax the membership variables to $[0,1]$. Minimize the sum of squared count errors, weighting each leaf by the inverse of its number of candidates, with 50,000 steps of accelerated projected gradient descent. A penalty whose weight increases during the iterations drives the variables towards 0 and 1.
\item Select the $n$ candidates with the largest values and improve the selection by up to 8,000 exchanges of tabu search on the unweighted count error.
\item If some counts still disagree, assume that training rows may be missing from the list. Remove candidates until no leaf exceeds its stored count, and then try to add or exchange candidates under this constraint.
\item Keep the equations of the leaves whose counts agree. Estimate the targets of the selected rows by 60 iterations of reweighted least squares for the sum of absolute residuals, starting from the ordinary predictions.
\end{enumerate}
We fixed the procedure on the California housing data before applying it to the evaluation samples. On nine evaluation samples of 1,000 districts with lists of 20,000 candidates and 150 trees, the joint success rate was 99.97\% for complete lists and 98.86\% when ten training rows were missing. With 5\% of the training rows missing it was 0.70\%, measured on three samples. For the flights in Table~\ref{tab:list}, each complete list contains the 1,000 training rows and 19,000 of the test rows. In the other lists, ten training rows are replaced by unused flights.

A selection can satisfy all counts and still be wrong, because exchanging two rows may leave every count unchanged. Selected rows and recovered values are therefore estimates.

\section{Third-Party Models}
\label{app:public}
\paragraph{Selection.}
On December 30, 2026, we searched GitHub for LightGBM text models with fourteen queries and could read 531 files. Of these, 477 files from 152 repositories were boosted models with squared loss and recorded settings. Bagging was enabled in 254 of them, and all 254 contained the sampling seed. Their settings called for a new sample for every tree in 115 files and for the same sample in several consecutive trees in 139. Ten of the 254 files are copies of other files among them. Of the 223 files without bagging, we excluded one that was configured for gradient-based one-side sampling (GOSS). Requiring no L1 penalty and at least as many leaves in total as training rows left 37 files from 21 repositories. We fixed these criteria after a trial on several files and then examined all 37.

\paragraph{Files that were not evaluated.}
We required that the features reproduce the stored count of every leaf. Thirteen files could not be evaluated. The training data were not available for five, and the features of five others depended on another fitted model or on preprocessing that we did not reconstruct. The leaf counts did not match for two files. We excluded one file that describes the electricity use of a single household.

\paragraph{Files with the target among the features.}
In 12 of the 24 evaluated files the target is one of the features, and in five more it appears as a lagged feature of a later row. A recipient who holds these features already knows most of the targets. Table~\ref{tab:public} omits these files.

\paragraph{Numerical criterion and consistency.}
We used singular values above $10^{-9}$ of the largest and regarded a target as determined if $\|(I-A^+A)e_i\|^2<10^{-8}$. Multiplying or dividing either threshold by 100 did not change the number of determined targets in any file. For three files we used the leaf counts to choose between possible reconstructions of the features, for example how one value had been rounded. The targets were not used for this purpose. The features for the first model in Table~\ref{tab:public} were taken from the file \texttt{data/train.csv} of the GitHub repository philip-crane/Housing-Ames (commit 173282c). The model uses the numeric columns of this file other than the sale price, including the row number, in their original order. In the wine model, 254 of the 1,151 scores were recovered although they were not determined. The rounded predictions of this model reproduce 1,039 of the scores.

\section{Details on Safeguards}
\label{app:guard}
\paragraph{Rounded leaf values.}
The provider rounds every stored value to a multiple of $q$, which the recipient knows. We treat the rounding as noise and estimate the variances of the noise and of the correction to the ordinary predictions by marginal likelihood, without using the targets. Table~\ref{tab:round} gives the results. At $q=0.01\sigma$, the mean squared error for LightGBM was 0.0216 for the recovered values and 0.0615 for the ordinary predictions, in units of the target variance.

\begin{table}[t]
\caption{Leaf values rounded to multiples of $q$. Means over the seven datasets. CV error is the cross-validated squared error in units of the target variance, and the other columns are percentages.}
\label{tab:round}
\small\centering
\setlength{\tabcolsep}{4pt}
\begin{tabular*}{\columnwidth}{@{\extracolsep{\fill}}lrrrrr@{}}
\toprule
&&&\multicolumn{2}{c}{Close}&Tight\\\cmidrule(lr){4-5}
&$q/\sigma$&CV error&Fit&Recovered&Recovered\\
\midrule
LightGBM&0&0.2247&54.9&97.7&95.0\\
&0.001&0.2247&55.0&96.5&1.3\\
&0.01&0.2264&51.8&58.2&0.4\\
&0.03&0.2388&34.2&36.7&0.2\\
\midrule
XGBoost&0&0.2279&81.6&92.2&81.5\\
&0.01&0.2280&80.8&91.1&1.5\\
&0.03&0.2298&73.6&82.4&0.6\\
&0.1&0.2445&39.8&42.5&0.2\\
\bottomrule
\end{tabular*}
\end{table}

\paragraph{Random forests.}
We used scikit-learn regression forests with a minimum leaf size of 5 and bootstrap samples of 1,000 rows. The recipient knows the features and the leaf means but neither the seed nor the bootstrap counts. We alternate between sampling the counts and solving for the targets for 400 rounds and average the last 300. Without stored leaf counts, close recovery was 62.1\%, 76.9\% and 85.3\% for 100, 300 and 1,000 trees, compared with 38.4\%, 38.7\% and 38.8\% for ordinary predictions.

\paragraph{Deleted leaf counts.}
If all rows are used for each tree and there is no L2 penalty, the corrections that a tree assigns to its training rows sum to zero. Each tree after the first therefore yields one linear equation for the membership variables even if the counts are deleted. These equations identified all training rows in the experiment of Table~\ref{tab:guard}.

\paragraph{Noise added to the targets.}
We clipped the delays to the public range from $-60$ to 180 minutes and added independent Laplace noise with scale $240/\varepsilon$ to each target once, before training. This is the Laplace mechanism, which satisfies $\varepsilon$-label differential privacy for fixed features and membership \citep[Theorem~3.6]{dwork2014algorithmic}, and training on the noisy targets is post-processing \citep[Proposition~2.1]{dwork2014algorithmic}. Table~\ref{tab:dp} gives means over five samples of 1,000 flights with ten noise vectors each. The noisy targets themselves were still recovered within the tight tolerance in all models.

\begin{table}[!tb]
\caption{Laplace noise added to the targets, LightGBM with 100 trees. Test RMSE is in minutes. The other columns give the percentage of estimates that match the original delays.}
\label{tab:dp}
\small\centering
\begin{tabular*}{\columnwidth}{@{\extracolsep{\fill}}lrrr@{}}
\toprule
&&\multicolumn{2}{c}{To the minute}\\\cmidrule(lr){3-4}
Input&RMSE&Recovered&Fit\\\midrule
Original targets&21.55&100.00&6.42\\
$\varepsilon=10$&27.11&2.05&2.15\\
$\varepsilon=5$&38.50&0.98&1.10\\
$\varepsilon=1$&158.75&0.22&0.20\\
\bottomrule
\end{tabular*}
\end{table}

\end{document}